%% file: main.tex
\pdfoutput=1
\RequirePackage[T1]{fontenc}
\documentclass[conference]{IEEEtran}
\IEEEoverridecommandlockouts
\usepackage{times}
\usepackage{amsmath,amssymb}
\usepackage{graphicx}
\usepackage{booktabs,tabularx,pifont}
\usepackage[table]{xcolor}
\definecolor{cvprblue}{rgb}{0.21,0.49,0.74}
\definecolor{manicycletableblue}{HTML}{E8F1FB}

\usepackage[numbers]{natbib}
\usepackage{multicol}
\usepackage[bookmarks=true,colorlinks=true,allcolors=cvprblue]{hyperref}

\hypersetup{pdfauthor={Guangqi Jiang, Guanxing Qu, Ningyue Wang, Mengyu Chen, Jia Jia, Huazhe Xu, Xueyan Zou},pdftitle={ManiCycle: Closing the Loop on Policy Self-Improvement with Weight Editing}}

\begin{document}

\title{ManiCycle: Closing the Loop on Policy Self-Improvement with Weight Editing\vspace{-12pt}}

\author{%
  \IEEEauthorblockN{%
    Guangqi Jiang$^{*}$ \qquad Guanxing Qu$^{*}$ \qquad
    Ningyue Wang \qquad Mengyu Chen \\
    Jia Jia \qquad Huazhe Xu \qquad Xueyan Zou}
  \IEEEauthorblockA{%
    Tsinghua University \qquad $^{*}$ Equal contribution \\
    \url{https://manicycle.github.io}}
}

\makeatletter
\def\@IEEEaftertitletext{%
  \vspace{-10pt}%
  \noindent\begin{minipage}{\textwidth}
    \centering
    \includegraphics[width=.94\linewidth]{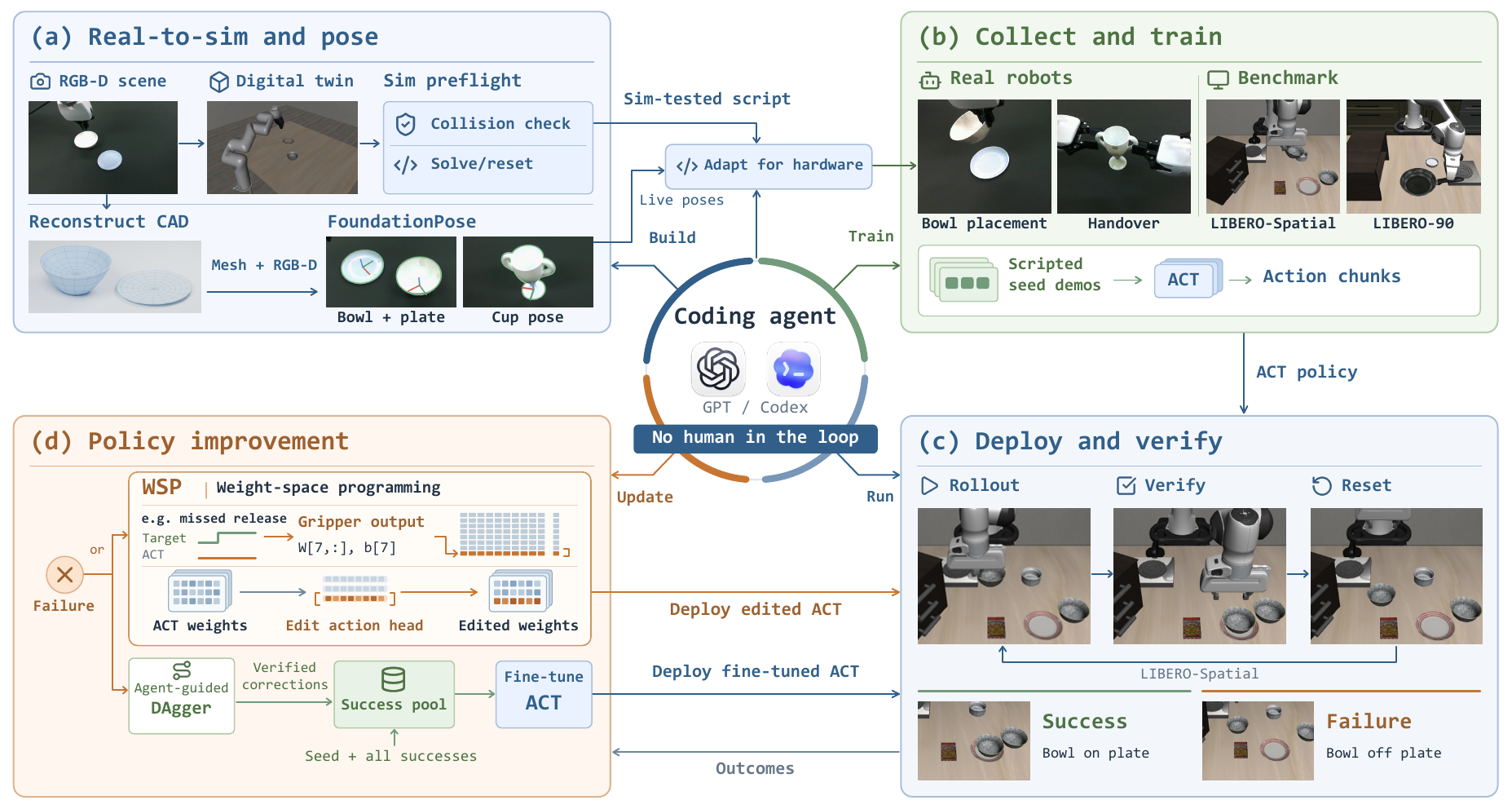}\par
    \def\@captype{figure}%
    \caption{ManiCycle in simulation and on hardware.
      \textbf{(a) Real-to-sim and pose.} The agent builds a digital twin, tests task and reset
      scripts in simulation, and adapts them to hardware using live object 6D pose estimation.
      \textbf{(b) Collect and train.} Verified script-adapted executions provide demonstrations for
      training an imitation policy.
      \textbf{(c) Deploy and verify.} The system automatically runs policy rollouts, verifies outcomes,
      and resets the scene.
      \textbf{(d) Policy improvement.} Failure evidence guides direct weight editing or
      DAgger-style fine-tuning on verified corrections~\cite{ross2011dagger}.
      ManiCycle runs the cycle autonomously after task and workstation configuration.
      We tested both update methods on hardware.}
    \label{fig:manicycle-teaser}
  \end{minipage}\par\medskip
}
\makeatother
\maketitle

\begin{abstract}
Developing reliable manipulation policies requires human effort to collect demonstrations, reset scenes, and diagnose deployment failures. ManiCycle autonomously runs this cycle after task and workstation configuration. A coding agent develops task and reset programs, collects verified demonstrations, and trains an initial visuomotor policy. It uses rollout evidence to choose between fine-tuning on targeted demonstrations and direct weight editing, then evaluates the resulting policy in closed-loop trials. On held-out starts across 17 LIBERO tasks, success rises from 64.52\% for initial ACT (R1) to 79.57\% after one ManiCycle update (R2) and 84.68\% after two (R3), compared with 74.19\% for ACT with random-start demonstrations. On hardware, weight editing raises success from 15.4\% to 76.9\% for cup handover and from 69.2\% to 84.6\% for bowl placement. For coin insertion, success rises from 0\% to 38.5\% with 20 demonstrations, from 53.8\% to 92.3\% with 40, and from 92.3\% to 100\% with 60.
\end{abstract}

\IEEEpeerreviewmaketitle

\section{Introduction}
\input{sections/related-work-table}
Learning a manipulation policy that works across object poses, grasps, and contact conditions requires varied physical experience~\cite{huang2026scaling, jiang2026crosshand, sun2026asymeef}. Gathering that experience can consume much of the human effort in a robot learning study~\cite{khazatsky2024droid,jiang2025robots}. Human work also continues after data collection. When a policy fails in deployment, a researcher inspects the execution, decides whether to collect a correction or change the policy, and runs another experiment to see whether the change helped~\cite{xiao2026enpire}. Each new round can bring the researcher back to the workstation.

\textbf{\textit{Could a research agent take over this work, from collecting the first demonstrations to improving a policy over successive deployments?}} Prior work shows that coding agents can write manipulation programs from perception and control primitives~\cite{liang2022codeaspolicies}, revise them using execution feedback~\cite{fu2026capx}, and retain successful repairs as reusable skills~\cite{lu2026aspire}. Such programs can collect demonstrations for an initial policy and reset the scene between trials~\cite{liu2026embodiedswe}. Once the policy is deployed, the agent must decide whether a failure calls for corrective demonstrations or reveals a specific error it can fix directly in the policy.

Existing systems use deployment experience in different ways. RAX turns successful action sequences discovered during online exploration into reusable control programs~\cite{huang2026scaling}. ENPIRE relies on human feedback to establish task-specific reset and verification procedures before autonomous policy search begins~\cite{xiao2026enpire}. Recova and GSWorld both use DAgger~\cite{ross2011dagger} to improve policies. Recova calls on an operator when autonomous recovery fails~\cite{liu2026recova}, while GSWorld reconstructs the failure state to collect corrections only in simulation~\cite{jiang2025gsworld}. Cl\'{e}o also uses a simulated teacher, so its corrections depend on how faithfully the simulator reproduces the sim-to-real physical interaction~\cite{zhang2026cleo}.

We present ManiCycle, a research agent system for training and improving manipulation policies on an unattended workstation (Fig.~\ref{fig:manicycle-teaser}). Given a task specification, the agent reconstructs the workstation in a digital twin, develops task and reset programs, and checks their motions for collisions across different object layouts. The agent then debugs both programs on hardware using camera estimates of object poses~\cite{wen2024foundationpose} and robot feedback before using them to execute the task and restore the scene. A verifier checks task completion and confirms that the next trial starts from the intended configuration. Verified demonstrations train an initial ACT policy~\cite{zhao2023act} that acts from RGB images and robot proprioception.

After deployment, the agent retains observations, commands, and outcomes from every trial and compares failures with nearby successes to locate the first visible deviation and decide which update to test. A missed grasp at an unfamiliar pose can trigger collection of verified demonstrations at that pose for DAgger-style fine-tuning~\cite{ross2011dagger}. For repeatable action errors such as a missed gripper release, we apply weight-space programming~\cite{takehi2026weightspace} and check the edit by replaying recorded observations. The agent then compares the candidate with its parent from matched starts to decide which policy to carry into the next round. We evaluate successive updates in LIBERO~\cite{liu2023libero} and test both update methods on hardware.

Our contributions are as follows.
\begin{enumerate}
    \item We develop an autonomous system that collects demonstrations, trains a manipulation policy, and improves it over successive deployments on a configured workstation.
    \item A digital twin screens task and reset motions for collisions before hardware deployment.
    \item We adapt weight-space programming~\cite{takehi2026weightspace} to repair action errors and check proposed edits on recorded trials.
    \item On the LIBERO test starts, ManiCycle reaches 84.68\% success in R3, gaining 5.11 percentage points over R2. Weight editing improves all three hardware tasks, including coin insertion with 20 demonstrations, where initial ACT completed no trials successfully.
\end{enumerate}

\begin{figure*}[!t]
  \centering
  \includegraphics[width=\textwidth]{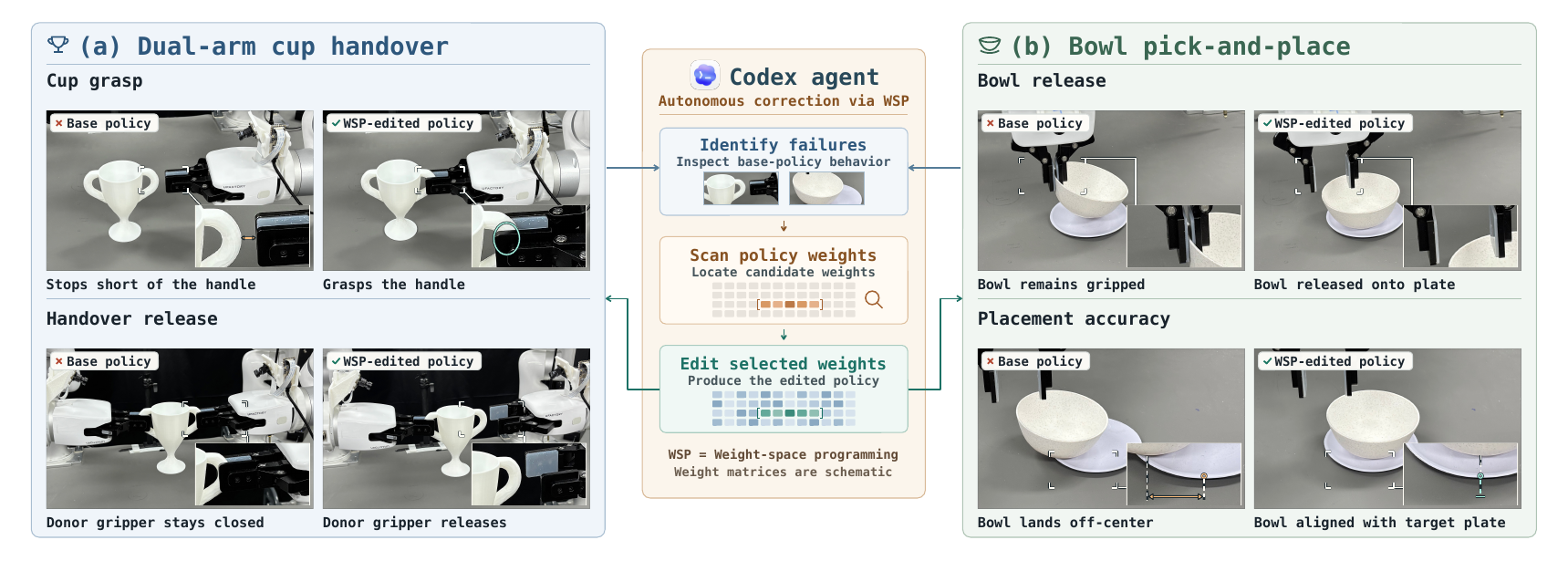}
  \caption{Weight-space programming on the physical robot. The center panel shows how the agent identifies a failure in the base policy, locates candidate weights, and edits them. \textbf{(a)} During cup handover, the edited policy grasps the handle and opens the giving gripper to complete the transfer. \textbf{(b)} During bowl pick-and-place, the edited policy releases the bowl and aligns it with the target plate.}
  \label{fig:wsp-closeups}
\end{figure*}

\section{Related Work}

\subsection{Agentic Policy Improvement for Robotic Manipulation}
Table~\ref{tab:policy-improvement} compares manipulation systems on hardware, using the xArm experiments for ManiCycle. Appendix~\ref{app:comparison} defines the columns. RAX compiles successful action sequences into reusable programs~\cite{huang2026scaling}. RATs acquires skills through self-directed play and retrieves them from a frozen library at test time. An ill-suited skill can hurt performance, and the available control primitives constrain the motions it can express~\cite{zhang2026rats}. Other agents revise the code itself. ASPIRE stores validated repairs as reusable skills~\cite{lu2026aspire}, and ACE-CaP-0 refines control programs on hardware~\cite{ace2026cap}. RACaP refines control APIs in paired simulation trials and distills high-level decisions into a local model~\cite{li2026racap}.

Agents can also collect new training data. SEAR trains a VLA on simulated demonstrations from code teachers and evaluates code policies and live agents on hardware~\cite{wang2026sear}. ENPIRE gives the agent a broader choice among control programs and learning algorithms~\cite{xiao2026enpire}. Recova~\cite{liu2026recova} and GSWorld~\cite{jiang2025gsworld} use DAgger~\cite{ross2011dagger} to turn failures into new supervision. Recova seeks human help when recovery fails. GSWorld reconstructs failure states and collects corrections only in simulation. Cl\'{e}o uses hardware trials to refine a simulated teacher and its training data~\cite{zhang2026cleo}. In both GSWorld and Cl\'{e}o, the simulator must reproduce the physical interaction relevant to the correction.

Several systems require human input on hardware~\cite{lu2026aspire,ace2026cap,xiao2026enpire,liu2026recova}. ManiCycle uses rollout evidence to choose between corrective fine-tuning and direct weight edits. On both configured xArm tasks, the agent autonomously screened programs in simulation, trained ACT on verified demonstrations it collected on hardware, and compared edited and parent policies from matched starts.

\subsection{Robot-Use Agents and Manipulation Harnesses}
Robot-use agents (RUAs) can issue commands through a robot's native software interface~\cite{chu2026openrua,xu2026physicalagent} or use a common harness across robots or models~\cite{qu2026roboharness,yuan2026unirobot}. PEAR and Neso train agents through reinforcement learning in simulation~\cite{tang2026pear,li2026neso}. To reduce inference latency, Fast-RUA combines concise reasoning with 3D perception tools~\cite{guo2026fastrua}, while Lento uses compact observations and actions without explicit reasoning traces~\cite{zhang2026lento}.

Controlled studies examine how scene geometry, action interfaces, and access to learned policies affect manipulation~\cite{wang2026justrua,yao2026ebench,lai2026harness}. Robo-Harness K1 provides depth measurements and grasp candidates~\cite{li2026k1}, MobileRUA overlays arm reachability on camera images~\cite{song2026mobilerua}, and SafeHarness shows candidate routes around obstacles~\cite{xu2026safeharness}.

During contact, the robot often needs to respond between agent decisions. Harness VLA delegates contact-rich motions to a frozen policy~\cite{zhang2026harnessvla}. Contact Harness uses textual skills to help a frozen vision-language model interpret visual, force, and tactile feedback while a compliant controller adjusts motion in real time using measured forces~\cite{shan2026contactharness}. Harness$^2$ trains specialized skills for stages requiring precise control~\cite{li2026harness}.

Execution monitors can track progress toward commanded targets~\cite{li2026motormind,ye2026manipisa}, report deviations~\cite{wang2026auriga}, or request replanning~\cite{deng2026dynaharness}. SERA and Embodied-Harness also use past attempts to revise the guidance available to the agent~\cite{du2026sera,fan2026embodiedharness}.

Diffusion Reward uses video diffusion to learn rewards from expert demonstrations~\cite{huang2024diffusionreward}. ManiCycle uses task-specific verifiers to score rollouts.

\subsection{Weight-Space Programming}
Make-An-Agent generates policy weights from demonstrations via conditional diffusion~\cite{liang2024makeanagent}. Weight-space programming (WSP) lets a language model inspect and edit an existing policy's weights~\cite{takehi2026weightspace}. Applications in robotics include repairing instruction grounding~\cite{zhang2026debug}, correcting systematic grasping errors~\cite{koterov2026patch}, and adapting policies to sim-to-real shifts~\cite{raza2026repair}. ManiCycle uses WSP to repair repeatable action errors in ACT, checks the predicted effect on recorded observations, and evaluates the edit in closed-loop trials.

\input{sections/method}

\begin{figure}[!tb]
  \centering
  \includegraphics[width=\columnwidth]{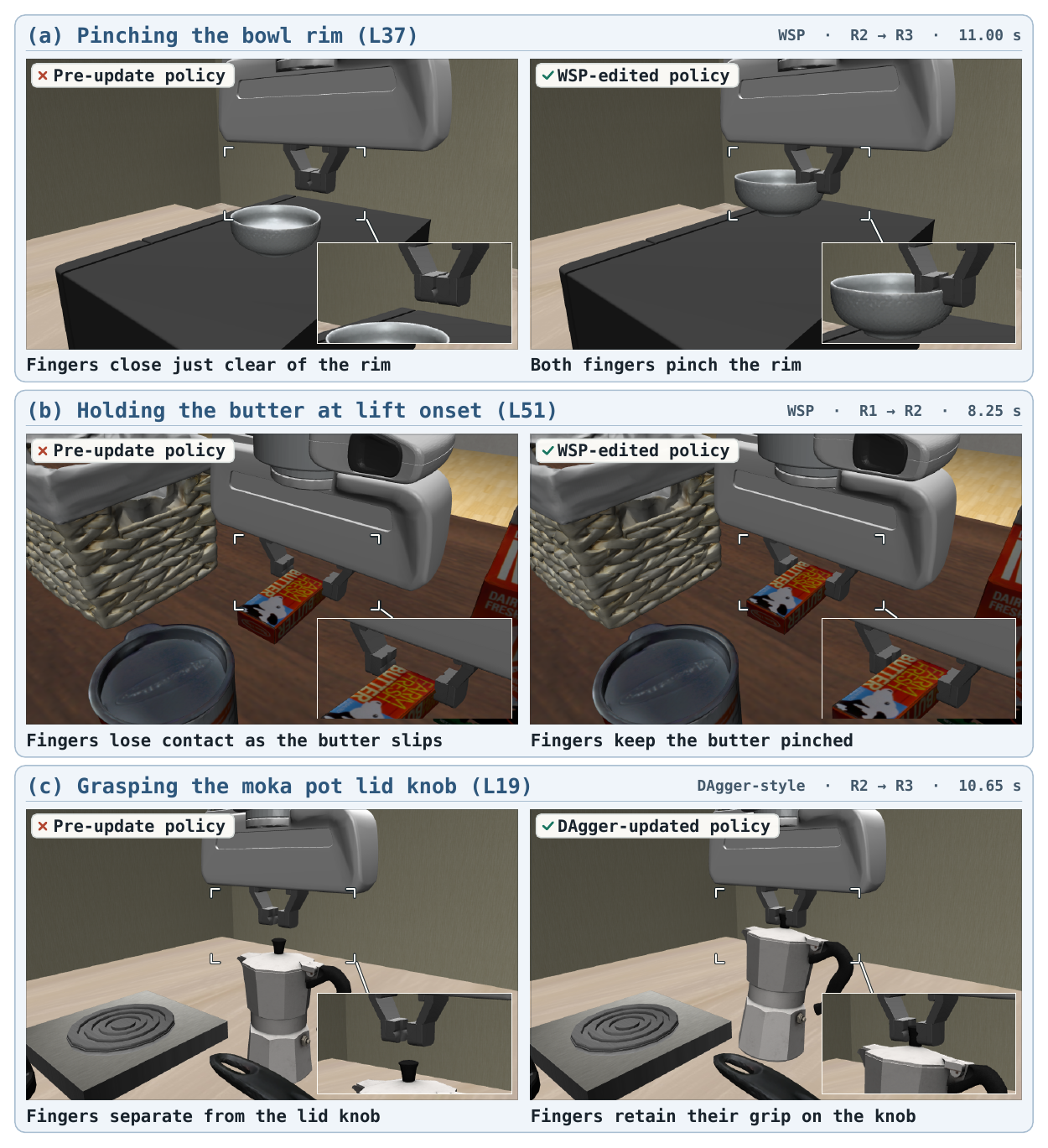}
  \caption{LIBERO grasps before and after policy updates. Weight edits improve contact with the bowl rim (L37) and the butter at lift onset (L51). After DAgger-style fine-tuning, the gripper holds the moka pot lid knob (L19).}
  \label{fig:libero-policy-updates}
\end{figure}

\begin{figure*}[!t]
  \centering
  \includegraphics[width=\textwidth]{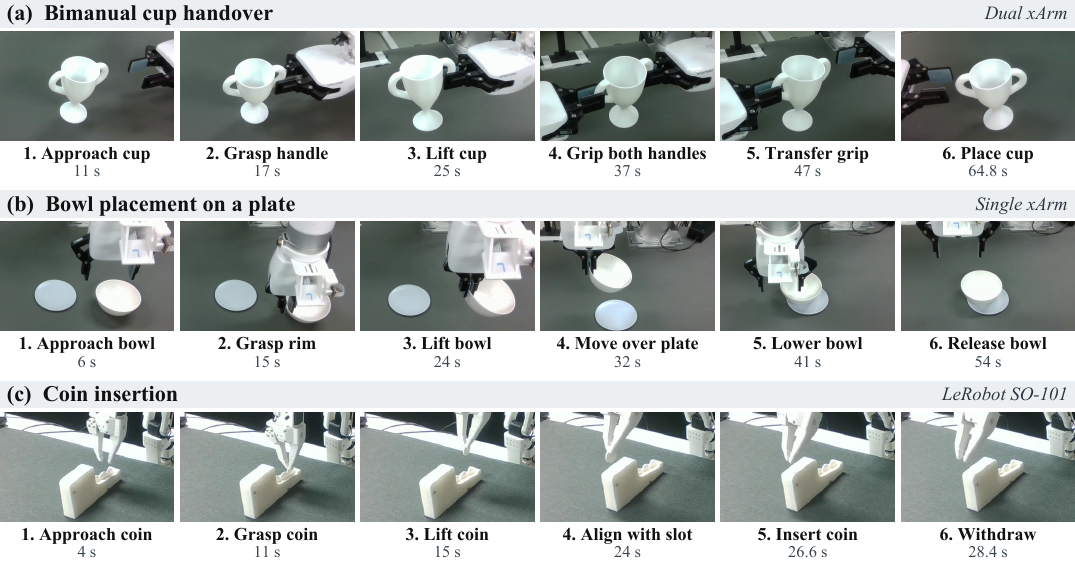}
  \caption{Real-robot executions of (a) bimanual cup handover, (b) bowl placement, and (c) coin pickup and insertion. Each row shows six stages of one trial, with elapsed time below each frame.}
  \label{fig:hardware-sequences}
\end{figure*}

\section{Simulation Experiments}
\label{sec:simulation-experiments}

\subsection{Experimental Setup}

All methods share 372 held-out test starts across 17 LIBERO tasks~\cite{liu2023libero}
(15 LIBERO-90 and two LIBERO-Spatial).
The agent diagnoses failures and selects checkpoints on separate development starts.
We freeze checkpoints before testing. Table~\ref{tab:libero-results} pools starts across tasks
and counts success when the native task predicate holds within 600 control steps.
R1 is the initial ACT policy or CaP-X
program~\cite{fu2026capx}. R2 and R3 follow one and two updates,
respectively. The RATs baseline revises the initial program using reusable
skills~\cite{zhang2026rats}.

\subsection{Comparison with Baselines}

ManiCycle R3 achieves the highest overall success rate on the shared
LIBERO test starts (84.68\%, Table~\ref{tab:libero-results}). It exceeds initial
ACT by 20.16 percentage points and CaP R3, the strongest code baseline,
by 25.81 points. The advantage varies by task. On L49, for example,
CaP R3 solves all 20 starts and ManiCycle solves 13.

Overall success rose in both evaluated update rounds
(Fig.~\ref{fig:libero-update-trends}), from 64.52\% for initial ACT (R1)
to 79.57\% in R2 and 84.68\% in R3. Across the 372 test starts, the
two updates yielded net gains of 56 and 19 successes, respectively. CaP shows a
similar trend across revisions, rising from 13.98\% to 40.86\% and then
58.87\%.

\subsection{Effects of Deployment-Guided Updates}

\paragraph{Does additional training data help?}
ACT+Rand adds demonstrations from random starts to the original ACT
training set and raises test success from 64.52\% to 74.19\%.

\paragraph{Comparison with random augmentation}
ManiCycle R3 exceeded ACT+Rand by 10.48 percentage points overall
and achieved higher success on 16 of 17 tasks. ACT+Rand led on L39. Figure~\ref{fig:libero-policy-updates} shows improved gripper
contact after weight editing on L37 and L51 and a more stable grasp
after targeted fine-tuning on L19. Appendix~\ref{app:paired-updates} compares failed initial ACT rollouts with successful updates from matched starts across all 17 tasks.

\paragraph{Does a second update recover first-round failures?}
For each task, we compare candidates with their R2 parent on development
starts and select the candidate with the largest positive net gain. We retain
the parent if no candidate improves. Eight tasks adopt a new checkpoint.
On the paired test starts, 22 R2 failures become successes and three R2
successes become failures, raising overall success by 5.11 percentage points.

\section{Hardware Experiments}
\label{sec:hardware-experiments}

\begin{figure}[!ht]
  \centering
  \includegraphics[height=.31\columnwidth]{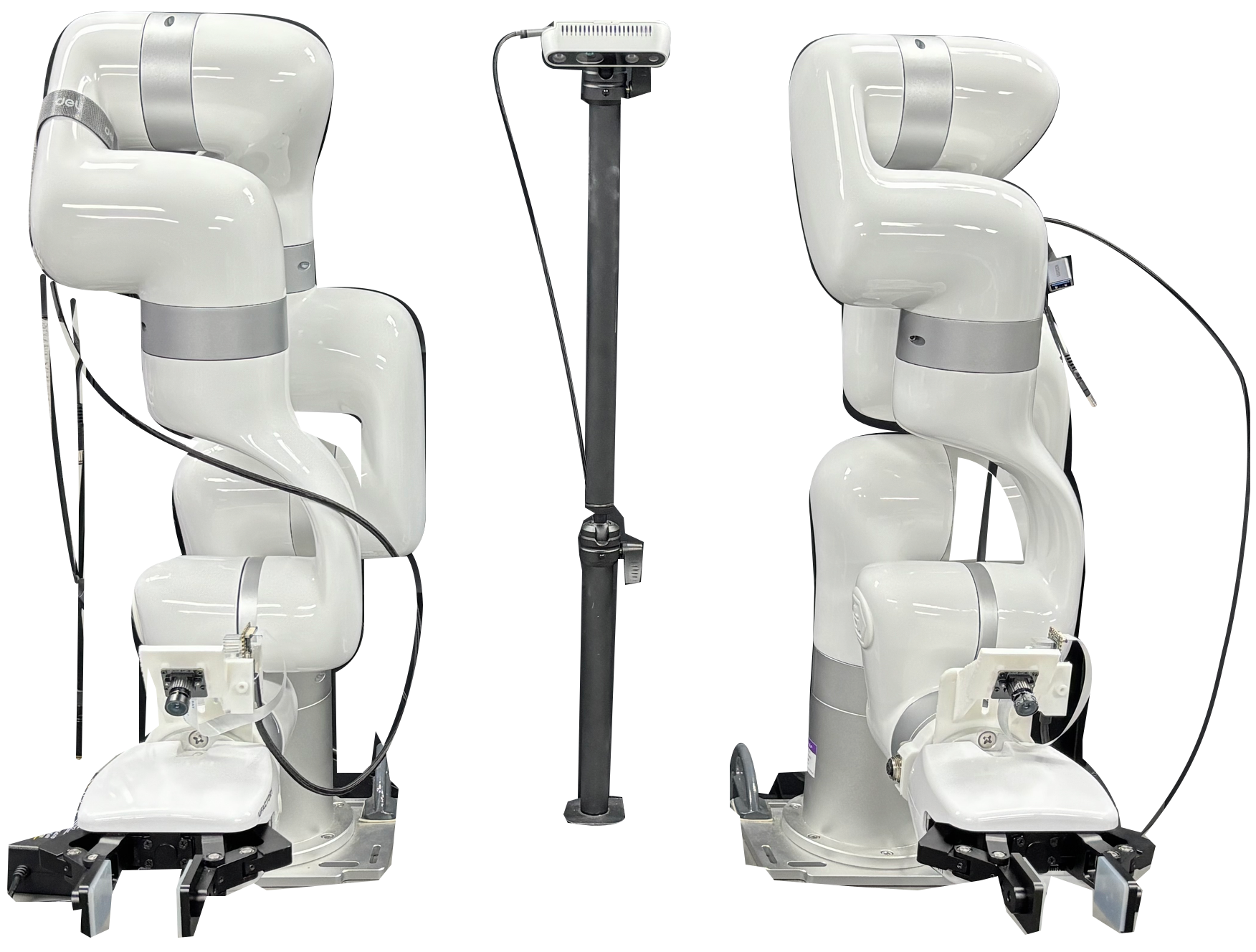}\hfill
  \includegraphics[height=.31\columnwidth]{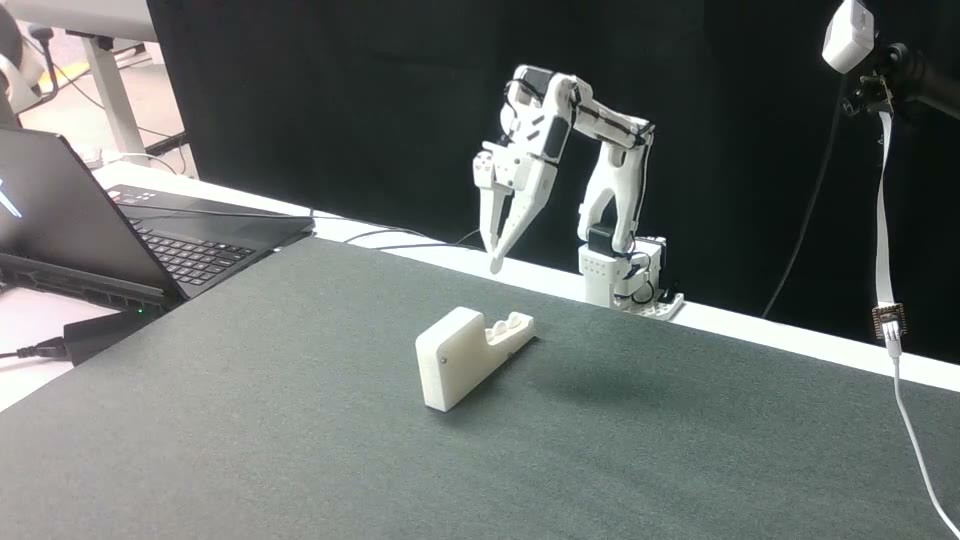}
  \caption{Robot workstations. The dual xArm setup (left) includes two wrist cameras and an external camera. The LeRobot SO-101 setup (right) includes a slotted fixture for coin insertion.}
  \label{fig:hardware-setup}
\end{figure}

\begin{figure}[!ht]
  \centering
  \includegraphics[width=\columnwidth]{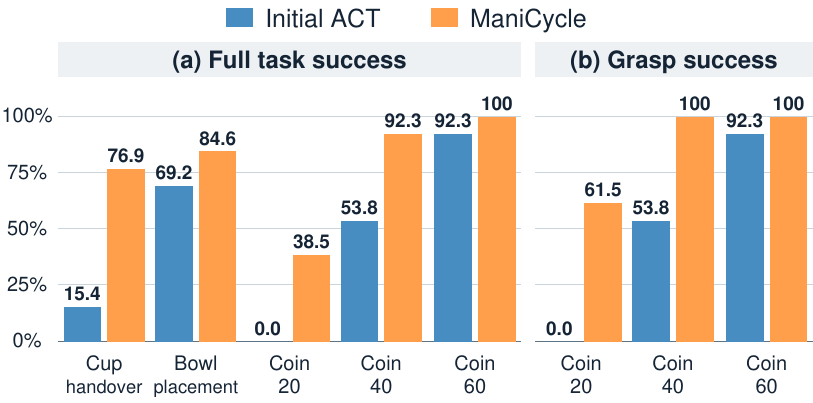}
  \caption{Numbers below Coin denote training demonstrations. Each rate is based on 13 trials.}
  \label{fig:hardware-policy-comparison}
\end{figure}

Figures~\ref{fig:hardware-sequences}--\ref{fig:hardware-policy-comparison} show the task sequences, both robot workstations, and success rates for the three evaluated tasks.

\paragraph{xArm}
We evaluated bimanual cup handover with stable placement and single-arm bowl placement on a plate. After configuration, ManiCycle collected demonstrations, trained ACT, and tested weight edits unattended. For handover, we also tested DAgger-style fine-tuning (Sec.~\ref{sec:policy-improvement}). The agent added verified corrections from scripted teacher takeovers on the robot to the original ACT training set.

On 13 paired starts per task, direct weight editing raised success from 15.4\% to 76.9\% for handover and from 69.2\% to 84.6\% for bowl placement.

\paragraph{LeRobot SO-101}
We verified insertions on video within 85~s for 20 and 40 demonstrations and 90~s for 60. A post hoc score gives half credit for lifting the coin and half for insertion.

With 20 demonstrations, weight editing raised grasp success from 0\% to 61.5\% and insertion success from 0\% to 38.5\%. The mean score rose from 0\% to 50.0\%.

With 40 demonstrations, grasp success rose from 53.8\% to 100\% and insertion success from 53.8\% to 92.3\%. The mean score rose from 53.8\% to 96.2\%. One coin slipped after lift-off. An operator retrieved and replaced it after the next two successful insertions.

With 60 demonstrations, both grasp and insertion success rose from 92.3\% to 100\% after fine-tuning on nine original demonstrations and editing the action head.

\raggedbottom
\section{Conclusion} 
\label{sec:conclusion}

ManiCycle runs unattended once the task and workstation are configured. The agent uses a digital twin to check task and reset programs, debugs them on the robot, and trains ACT on verified demonstrations. When a rollout fails, the recorded observations and commands help the agent decide whether to collect a corrective demonstration or edit the policy weights.

On 372 held-out LIBERO starts, success rose from 64.52\% for initial ACT to 79.57\% after one update and 84.68\% after two. The second update recovered 22 previously failed starts and introduced three failures. Weight editing improved both xArm tasks. On the SO-101, coin insertion success rose from 0\% to 38.5\% with 20 demonstrations, from 53.8\% to 92.3\% with 40, and from 92.3\% to 100\% with 60.


\clearpage

\bibliographystyle{plainnat}
\bibliography{references}

\onecolumn
\appendices
\section{LIBERO Failures and Policy Updates}
\label{app:paired-updates}
\begin{figure}[!h]
  \centering
  \includegraphics[page=1,width=\textwidth]{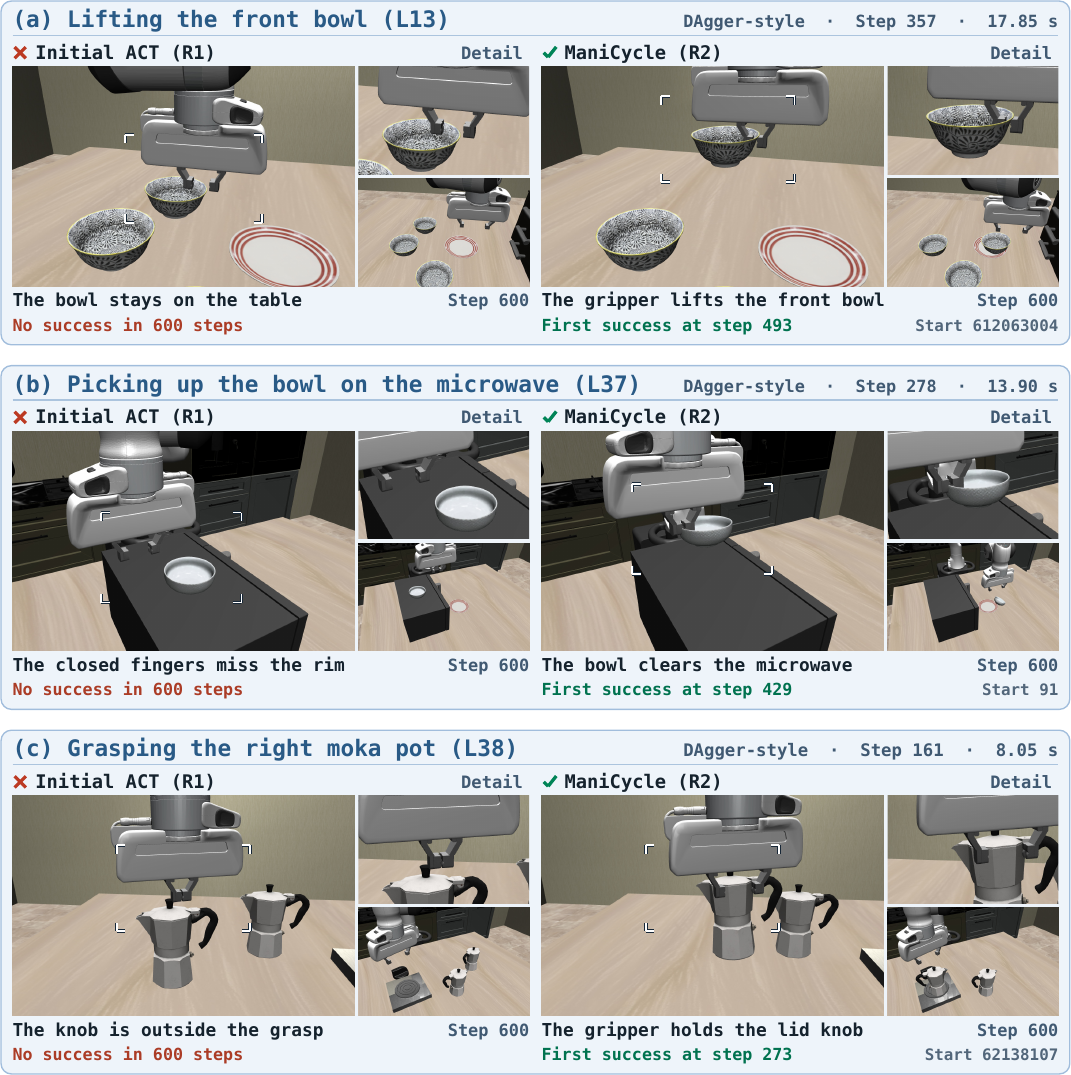}
  \caption{DAgger-style updates for grasping. The updated policies lift the front bowl (L13), grasp a bowl on the microwave (L37), and lift the right moka pot by its lid knob (L38).}
  \label{fig:paired-grasps}
\end{figure}

We extend Fig.~\ref{fig:libero-policy-updates} with one paired example per task. Each pair starts from the same simulator state. Initial ACT (R1) never satisfies the LIBERO task predicate within 600 steps. The updated policy reaches the goal at least once. Figures~\ref{fig:paired-grasps}--\ref{fig:paired-stove} use held-out starts from Table~\ref{tab:libero-results}. Figure~\ref{fig:paired-extra} uses two additional starts outside that test set.

The large frames show both policies at the same control step and camera angle. The upper inset magnifies the marked region. The lower inset shows the outcome at the indicated step. The controller runs at 20~Hz.

\clearpage
\begin{figure}[!t]
  \centering
  \includegraphics[page=2,width=\textwidth]{figures/ManiCycle_LIBERO_Paired_Updates.pdf}
  \caption{DAgger-style updates for transporting objects. The updated policies move a moka pot to the stove (L19), a tomato sauce can into the basket (L49), and a ketchup bottle into the tray (L58). The L19 pair compares R1 and R2 on a different start from Fig.~\ref{fig:libero-policy-updates}c.}
  \label{fig:paired-transport}
\end{figure}

\clearpage
\begin{figure}[!t]
  \centering
  \includegraphics[page=3,width=\textwidth]{figures/ManiCycle_LIBERO_Paired_Updates.pdf}
  \caption{DAgger-style updates for placement. In L09, the horizontal distance between the bowl and plate centers decreases from 36.6 to 12.3~mm at step 312. In L43, the gripper retains the bowl as it passes the cabinet edge. In L85, the robot carries the mug to the right of the caddy.}
  \label{fig:paired-placement}
\end{figure}

\clearpage
\begin{figure}[!t]
  \centering
  \includegraphics[page=4,width=\textwidth]{figures/ManiCycle_LIBERO_Paired_Updates.pdf}
  \caption{Weight-space programming (WSP) for pickup and transport. The edited policies retain the butter during the lift (L51), carry the pudding to the left of the plate (L69), and lift the bowl from the center of the table (S02). L51 shows the same trial as Fig.~\ref{fig:libero-policy-updates}b one second later.}
  \label{fig:paired-wsp}
\end{figure}

\clearpage
\begin{figure}[!t]
  \centering
  \includegraphics[page=5,width=\textwidth]{figures/ManiCycle_LIBERO_Paired_Updates.pdf}
  \caption{In L21, the WSP-edited policy lowers the pan onto the burner. Both policies knock over the nearby moka pot. In L60, the agent fine-tunes ACT on previously collected demonstrations before editing the weights. In L39, the R3 policy turns the knob farther than R1 and switches off the stove. The angles give the knob position at step 432.}
  \label{fig:paired-stove}
\end{figure}

\clearpage
\begin{figure}[!t]
  \centering
  \includegraphics[page=6,width=\textwidth]{figures/ManiCycle_LIBERO_Paired_Updates.pdf}
  \caption{Supplementary trials excluded from Table~\ref{tab:libero-results}. L42 uses a separate challenge start. S08 uses an earlier evaluation start, since R1 succeeded on all S08 starts in the main test set. The updated policy first satisfies the S08 predicate at step 501. The predicate holds intermittently through step 508 and is false at step 600.}
  \label{fig:paired-extra}
\end{figure}

\section{Comparison Criteria for Table~\ref{tab:policy-improvement}}
\label{app:comparison}
Unattended operation excludes setup and task changes. A dash indicates insufficient information.

\smallskip
\noindent\small
\begin{tabularx}{\linewidth}{@{}>{\bfseries}l X@{}}
  \toprule
  Agent code & An agent writes robot control programs. \\
  Learned local policy & A separately trained model deployed locally generates robot actions. \\
  Trains on real data & Physical robot trajectories contribute to policy training. \\
  Human in the loop & The listed steps require human assistance during the experiment. \\
  Unattended data collection & The system collects real-world demonstrations and resets the scene between trials without human help. \\
  Unattended testing & The system runs and scores trials and resets the scene without human help. \\
  Avoids sim2real & Deployment does not rely on transferring a policy or control program directly from simulation. \\
  DAgger-style corrections & Policy rollouts guide the collection of teacher corrections on hardware or in simulation. \\
  Direct weight edits & The system directly changes selected policy weights to correct an action error. \\
  Post-deployment updates & Feedback from robot trials informs changes to code, skills, or policy weights for later trials. \\
  \bottomrule
\end{tabularx}

\end{document}

%% file: sections/related-work-table.tex
\begin{table*}[!t]
  \centering
  \caption{Comparison of ManiCycle with related work on robotic manipulation.}
  \label{tab:policy-improvement}
  \footnotesize
  \definecolor{groupgray}{HTML}{F1F2EF}
  \setlength{\tabcolsep}{1.3pt}
  \renewcommand{\arraystretch}{1.0}
  \newcommand{\reported}{\textcolor[HTML]{008457}{\ding{51}}}
  \newcommand{\absent}{\textcolor[HTML]{BF4141}{\ding{55}}}
  \newcommand{\colhead}[2]{\textbf{\shortstack{#1\\#2}}}
  \begin{tabular*}{\textwidth}{@{\extracolsep{\fill}}l*{10}{c}}
    \toprule
    \textbf{Method} &
    \colhead{Agent}{code} &
    \colhead{Learned}{local policy} &
    \colhead{Trains on}{real data} &
    \colhead{Human in}{the loop} &
    \colhead{Unattended}{data collection} &
    \colhead{Unattended}{testing} &
    \colhead{Avoids}{sim2real} &
    \colhead{DAgger-style}{corrections} &
    \colhead{Direct}{weight edits} &
    \colhead{Post-deployment}{updates} \\
    \midrule
    \textbf{RACaP}~\cite{li2026racap} & \multicolumn{10}{c}{\textit{No hardware evaluation reported}} \\
    \midrule
    \rowcolor{groupgray}
    \multicolumn{11}{l}{\textit{Hardware experiments without a learned motor policy}} \\
    \textbf{RAX}~\cite{huang2026scaling} & \reported & \absent & \absent & Resets, guidance & \absent & \absent & \reported & \absent & \absent & \reported \\
    \textbf{RATs}~\cite{zhang2026rats} & \reported & \absent & \absent & -- & \absent & -- & \absent & \absent & \absent & \absent \\
    \textbf{ASPIRE}~\cite{lu2026aspire} & \reported & \absent & \absent & Resets, guidance & \absent & \absent & \reported & \absent & \absent & \reported \\
    \textbf{ACE-CaP-0}~\cite{ace2026cap} & \reported & \absent & \absent & Demos, resets & \absent & -- & \reported & \absent & \absent & \absent \\
    \textbf{SEAR}~\cite{wang2026sear} & \reported & \absent & \absent & Staging, scoring & \reported & \absent & \reported & \absent & \absent & \absent \\
    \midrule
    \rowcolor{groupgray}
    \multicolumn{11}{l}{\textit{Hardware experiments with a learned motor policy}} \\
    \textbf{ENPIRE}~\cite{xiao2026enpire} & \reported & \reported & \reported & Setup, demos & \reported & \reported & \reported & \absent & \absent & \reported \\
    \textbf{Recova}~\cite{liu2026recova} & \reported & \reported & \reported & Demos, scoring & \absent & \absent & \absent & \reported & \absent & \reported \\
    \textbf{GSWorld}~\cite{jiang2025gsworld} & \absent & \reported & \reported & \begin{tabular}[c]{@{}c@{}}Teleop., resets\end{tabular} & \absent & \absent & \absent & \reported & \absent & \reported \\
    \textbf{Cl\'{e}o}~\cite{zhang2026cleo} & \reported & \reported & \absent & -- & \reported & -- & \absent & \reported & \absent & \reported \\
    \midrule
    \rlap{\color{manicycletableblue}\rule[-\dp\strutbox]{\textwidth}{\dimexpr\ht\strutbox+\dp\strutbox\relax}}%
    \textbf{ManiCycle (ours)} & \reported & \reported & \reported & \textbf{None} & \reported & \reported & \reported & \reported & \reported & \reported \\
    \bottomrule
  \end{tabular*}
\end{table*}

%% file: sections/method.tex
\section{Method}
\label{sec:method}

ManiCycle runs a manipulation study from a task specification and a configured robot interface. Figure~\ref{fig:manicycle-teaser} shows the cycle. A coding agent develops task and reset programs, uses the task program to collect verified demonstrations, and trains an initial visuomotor policy. It then runs closed-loop trials, inspects the resulting evidence, and chooses how to improve the policy. The agent works between trials. A native controller executes each program or learned policy at the robot control rate.

\subsection{Real-to-Sim and Task Programs}
\label{sec:visual-interface}

A task specifies a goal $g$, a distribution over starting conditions $\rho_g$, a completion predicate $C_g$, and a reset postcondition. For hardware tasks, the agent builds a digital twin from workstation observations and metric object geometry. In simulation, it tests a task program and a separate reset program on nominal and perturbed layouts, evaluating outcomes independently of the task program. For bimanual handover, the agent samples both arm trajectories in the twin to check clearance between the arms and above the tabletop. On hardware, the controller also checks proposed motions for self-collisions and collisions with the other arm, the table, and the cameras.

The task program advances through stages such as approach, grasp, transfer, and placement using measured progress. The agent debugs both programs on the physical workstation. It replaces simulated object poses with calibrated camera estimates, replays recorded observations to check the resulting commands, and tests one motion segment at a time. For example, if an arm occludes the object during approach, the agent can revise the waypoint and retest the grasp before running a complete task and reset. When metric meshes are available, FoundationPose~\cite{wen2024foundationpose} registers and tracks objects from RGB-D observations and an instance mask. With $^{A}T_B$ denoting the transform from frame $B$ to $A$, the object pose used by the teacher is $^{W}T_O = {}^{W}T_C\,{}^{C}T_O$, where $W$, $C$, and $O$ denote the workstation, camera, and object frames. Programs use this task geometry to construct object-relative targets. The runtime checks and records the dispatched commands. The reference workflow requires the teacher to exceed 20\% task success on prespecified starts and pass the reset checks before batch collection.

\subsection{Demonstration Collection and Policy Training}
\label{sec:bootstrap}

The agent varies task-relevant start conditions, such as relative object placement, and checks the coverage of the starts the robot actually reached. Let $\mathcal{B}_0$ denote the initial batch of teacher rollouts and $Q(\tau)$ the indicator that trajectory $\tau$ passes the recording checks. The initial demonstration set is
\begin{equation}
  \mathcal{D}_0 = \{\tau \in \mathcal{B}_0 : C_g(\tau)=1,\ Q(\tau)=1\}.
  \label{eq:verified-demos}
\end{equation} Each trajectory links camera observations and proprioception to timestamped action targets and their execution records. Failed attempts, interruptions, and reset trajectories remain in the trial history. Training and validation sets are grouped by episode or collection session. Training statistics are computed on the training split, and action chunks are truncated or masked at episode boundaries and recording gaps.

We train Action Chunking with Transformers (ACT)~\cite{zhao2023act} on the verified task trajectories. The policy predicts a chunk of absolute joint and gripper targets from RGB images, measured joint positions, and gripper openings. For a batch with valid action targets, let $\hat a_{ik}$ and $a_{ik}$ denote the predicted and demonstrated normalized action vectors at offset $k$ of chunk $i$. The action reconstruction term for the hardware model is
\begin{equation}
  \mathcal{L}_{\mathrm{act}} =
  \frac{\sum_{i,k} m_{ik} w_k\,\lVert \hat a_{ik}-a_{ik}\rVert_1}
       {d\sum_{i,k} m_{ik} w_k},
  \label{eq:chunk-reconstruction}
\end{equation}
where $d$ is the action dimension, $m_{ik}$ masks invalid targets, and $w_k$ is the configured weight for that offset. ACT predicts 64 steps per chunk with 16 action coordinates for handover, eight for bowl placement, and six for coin pickup and insertion. The handover policy uses an external view and two wrist views. Bowl placement uses an overhead view and the active wrist view. The SO-101 uses one RGB view and proprioception. At 10~Hz, it averages up to 40 overlapping predictions for the current step.

\subsection{Deployment, Verification, and Reset}
\label{sec:rollout-verification}

We check that the checkpoint loaded by the deployment runtime reproduces training-side actions on recorded inputs, including action scaling and chunk execution. The policy then runs on live observations. The system records the checkpoint, measured start, proposed and executed commands, and the observed outcome. A task verifier scores each rollout before resetting the scene. For example, handover success requires transfer to the receiving gripper followed by stable placement. The reset program acts from the measured terminal state, and the verifier checks that the next start meets the task's reset postcondition. In LIBERO, the evaluator records the benchmark's native task predicate as the binary outcome reported in Table~\ref{tab:libero-results}. The agent can inspect intermediate conditions and action traces to interpret that outcome. For example, a failed drawer task can leave the bowl inside the drawer but the drawer still open.

\input{sections/libero-table}

\subsection{Policy Improvement from Rollout Evidence}
\label{sec:policy-improvement}

Each round starts from a frozen parent checkpoint. The agent compares failed trials with nearby successes, identifies the first observable deviation, and chooses what to test next using the trial history and the goal of the round. A missed grasp at an unfamiliar pose might motivate a new teacher demonstration. The same missed grasp could motivate a weight edit if the traces instead show a repeatable error in the gripper command. The agent can try either update, test both from the same parent, or evaluate their combination. It can also retain the parent or repair the sensing or execution interface when the evidence points there.

\paragraph{Targeted demonstration collection}
Following DAgger~\cite{ross2011dagger}, the deployed policy's rollouts identify conditions where additional teacher supervision is useful. When the evaluator can restore the visited state and the relevant history, the teacher can take over near the deviation. On hardware, the agent can also reset to a measured failure-associated start and collect a fresh teacher rollout. Let $\mathcal{B}^{\mathrm{corr}}_r$ be the teacher rollouts collected in response to failures at round $r$. Applying the admission rule in Eq.~\eqref{eq:verified-demos} gives
\begin{equation}
  \mathcal{D}_{r+1}=\mathcal{D}_r\cup
  \{\tau\in\mathcal{B}^{\mathrm{corr}}_r : C_g(\tau)=1,\ Q(\tau)=1\}.
  \label{eq:corrective-data}
\end{equation}
The candidate starts from a copy of the parent checkpoint and is fine-tuned on $\mathcal{D}_{r+1}$. We record which start conditions triggered collection and the number of new trajectories used.

\paragraph{Weight-space programming}
We apply weight-space programming~\cite{takehi2026weightspace} when the rollout evidence points to a testable error in the policy's action computation. The agent uses successful teacher commands as a reference, follows the computation from observations to dispatched actions, and proposes an edit with a predicted effect and a check on the behaviors to preserve. In the cup handover trial, the giving gripper stayed closed at transfer. The agent targeted its ACT gripper output for a weight edit. In the subsequent physical rollout, the giving gripper opened and released the cup to the receiving gripper (Fig.~\ref{fig:wsp-closeups}a). For an edit confined to row $j$ of the action head and its bias, the change in normalized output on a fixed decoder feature $h$ is
\begin{equation}
  \hat a'_j(h)-\hat a_j(h) = \Delta w_j^{\mathsf T} h + \Delta b_j .
  \label{eq:weight-edit}
\end{equation}
\begin{figure}[!b]
  \centering
  \includegraphics[width=\columnwidth]{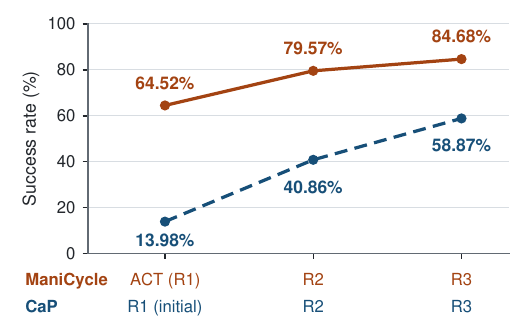}
  \caption{Success rates before and after two updates on 372 paired LIBERO
    test starts. R1 denotes initial ACT for ManiCycle and the initial CaP
    program for CaP.}
  \label{fig:libero-update-trends}
\end{figure}

The agent reloads the edited checkpoint and checks this prediction on recorded input sequences. Closed-loop trials then test the effect when the edited commands change the observations the policy receives.

\paragraph{Candidate evaluation}
Both update routes return to the same rollout and verification interface. We use a common success criterion for each task. LIBERO and xArm trials use paired starts, with pairing checked against measured initial conditions on xArm. For the SO-101, we compare separate batches of trials. For $N$ paired starts, let $y_i^{p},y_i^{c}\in\{0,1\}$ indicate unaided success for the parent and candidate on start $i$. The paired change in success rate is
\begin{equation}
  \Delta S = \frac{1}{N}\sum_{i=1}^{N}(y_i^{c}-y_i^{p})
           = \frac{n_{0\to1}-n_{1\to0}}{N}.
  \label{eq:paired-success}
\end{equation}
Here $n_{0\to1}$ counts repaired failures and $n_{1\to0}$ counts previously successful starts on which the candidate fails. We record assisted completions separately. The agent applies the prespecified acceptance criteria on development starts to decide which checkpoint becomes the parent of the next round. For the LIBERO results, we evaluate the resulting frozen checkpoints on held-out test starts. The system retains each attempt, checkpoint lineage, and evaluation result for subsequent diagnosis.

%% file: sections/libero-table.tex
\begin{table*}[!t]
  \centering
  \caption{LIBERO success rates (\%) on held-out test starts. Bold and underline mark the two highest distinct rates per column.}
  \label{tab:libero-results}
  \definecolor{groupgray}{HTML}{F1F2EF}
  \footnotesize
  \setlength{\tabcolsep}{2.65pt}
  \renewcommand{\arraystretch}{1.12}
  \begin{tabularx}{\textwidth}{X*{18}{r}}
    \toprule
    & \multicolumn{15}{c}{LIBERO-90} & \multicolumn{2}{c}{LIBERO-Spatial} & \\
    \cmidrule(lr){2-16}\cmidrule(lr){17-18}
    Method & L09 & L13 & L19 & L21 & L37 & L38 & L39 & L42 & L43 & L49 & L51 & L58 & L60 & L69 & L85 & S02 & S08 & Overall \\
    \midrule
    \rowcolor{groupgray}
    \multicolumn{19}{l}{\textit{Code-as-policy methods}} \\
    CaP R1~\cite{fu2026capx} & 0.00 & 0.00 & 20.83 & 0.00 & \underline{80.00} & 10.00 & 5.00 & 6.67 & 10.00 & 0.00 & 20.00 & 20.00 & 0.00 & 20.00 & 55.00 & 0.00 & 0.00 & 13.98 \\
    CaP R2~\cite{fu2026capx} & \underline{90.00} & 5.00 & 20.83 & 0.00 & \underline{80.00} & 16.67 & 5.00 & 6.67 & 0.00 & 0.00 & \textbf{100.00} & 75.00 & 80.00 & 20.00 & 55.00 & 58.33 & \textbf{100.00} & 40.86 \\
    CaP R3~\cite{fu2026capx} & \underline{90.00} & 5.00 & 20.83 & 0.00 & \underline{80.00} & \underline{83.33} & 5.00 & 43.33 & 70.00 & \textbf{100.00} & \textbf{100.00} & 75.00 & 80.00 & 25.00 & 55.00 & 62.50 & \textbf{100.00} & 58.87 \\
    RATs~\cite{zhang2026rats} & \underline{90.00} & 5.00 & 20.83 & 0.00 & \underline{80.00} & 13.33 & 0.00 & 60.00 & \underline{85.00} & 0.00 & 0.00 & 15.00 & \textbf{100.00} & 20.00 & 55.00 & 79.17 & 16.67 & 37.63 \\
    \midrule
    \rowcolor{groupgray}
    \multicolumn{19}{l}{\textit{Imitation policies}} \\
    ACT (R1)~\cite{zhao2023act} & 75.00 & 30.00 & 29.17 & 60.00 & 65.00 & 66.67 & 5.00 & \textbf{96.67} & \underline{85.00} & 30.00 & 65.00 & \underline{80.00} & \underline{95.00} & 65.00 & 60.00 & 70.83 & \textbf{100.00} & 64.52 \\
    ACT+Rand~\cite{zhao2023act} & \underline{90.00} & 55.00 & 37.50 & 70.00 & 75.00 & \underline{83.33} & \textbf{70.00} & 83.33 & 80.00 & 45.00 & 80.00 & \underline{80.00} & 90.00 & \underline{80.00} & 55.00 & \underline{87.50} & \underline{91.67} & 74.19 \\
    ManiCycle (R2) & \textbf{100.00} & \underline{60.00} & \underline{41.67} & \underline{75.00} & \underline{80.00} & 80.00 & 55.00 & \underline{93.33} & \textbf{90.00} & 50.00 & \underline{85.00} & \textbf{90.00} & \underline{95.00} & \textbf{85.00} & \underline{70.00} & \textbf{95.83} & \textbf{100.00} & \underline{79.57} \\
    \rowcolor{manicycletableblue}
    \textbf{ManiCycle (R3)} & \textbf{100.00} & \textbf{70.00} & \textbf{62.50} & \textbf{85.00} & \textbf{85.00} & \textbf{86.67} & \underline{60.00} & \underline{93.33} & \textbf{90.00} & \underline{65.00} & \underline{85.00} & \textbf{90.00} & \underline{95.00} & \textbf{85.00} & \textbf{85.00} & \textbf{95.83} & \textbf{100.00} & \textbf{84.68} \\
    \bottomrule
  \end{tabularx}
\end{table*}